\pdfoutput=1
\documentclass[conference]{IEEEtran}
\usepackage{times}
\usepackage[numbers]{natbib}
\usepackage{multicol}
\usepackage{amsmath,amssymb}
\usepackage{bm}
\usepackage{booktabs}
\usepackage{multirow}
\usepackage{makecell}
\usepackage{threeparttable}
\usepackage{xcolor}
\usepackage{graphicx}
\usepackage{algorithm}
\usepackage[noend]{algpseudocode}
\usepackage[bookmarks=true]{hyperref}
\hypersetup{pdfauthor={Beomjoon Lee, Wook Ko, Changjoo Nam},
  pdftitle={DARL-Pack: Dual-Attention Reinforcement Learning for Online 3D Bin Packing in Robotic Palletizing},
  pdfsubject={}, pdfkeywords={}}

\newcommand{\R}{\mathbb{R}}

\newcommand{\cO}{\mathcal{O}}

\newcommand{\cC}{\mathcal{C}}

\newcommand{\ours}{DARL-Pack}

\begin{document}
\bstctlcite{IEEEexample:BSTcontrol}

\title{DARL-Pack: Dual-Attention Reinforcement Learning for Online 3D Bin
Packing in Robotic Palletizing}

\author{\authorblockN{Beomjoon Lee\textsuperscript{1}, Wook Ko\textsuperscript{2}, Changjoo Nam\textsuperscript{1}}
\authorblockA{\textsuperscript{1}Department of Electronic Engineering, Sogang University\\
\textsuperscript{2}Department of Mechanical Engineering, Sogang University\\
b.lee@sogang.ac.kr, nasakw@sogang.ac.kr, cjnam@sogang.ac.kr}}

\maketitle

\begin{abstract}

The three-dimensional bin packing problem (3D-BPP) seeks to pack boxes into a container to maximize volume utilization.
The 3D-BPP is NP-hard even if all boxes are known in advance, and robotic palletizing compounds this difficulty with irrevocable placements and unknown later boxes.
Each placement must keep the stack in static equilibrium and be executable by the robot arm without collision.
Many methods approximate these conditions, checking stability with local rules and the robot after deciding the placement.
Their stacks can then collapse or block the arm for later boxes.
To address this, we propose Dual-Attention Reinforcement Learning for Packing (DARL-Pack), a framework that learns online packing decisions over admissible placements that the robot can execute and that keep the stack in static equilibrium.
The policy ranks admissible placements with two attention channels, one over the packed boxes and the other over the free space.
The contacts between the box at each placement and the stack are also encoded and combined with the outputs of both attention channels.
DARL-Pack checks static equilibrium and robot motion feasibility. Both checks build on the conditions themselves rather than local rules and are specialized to palletizing.
DARL-Pack achieves the highest volume utilization on average over one synthetic and three industrial datasets, and its placements cause no collapse or motion failure in simulation.

\end{abstract}

\IEEEpeerreviewmaketitle

\section{Introduction}\label{sec:intro}

The three-dimensional bin packing problem (3D-BPP) seeks to pack boxes into a container to maximize volume utilization.
The problem is NP-hard even when all boxes are known in advance~\cite{martello2000threedimensional}. In many logistics operations, however, boxes arrive one at a time in an uncontrolled sequence, for example on a conveyor, and each box must be placed without knowledge of the boxes that follow. This setting is known as the online 3D-BPP~\cite{zhao2021online}. In robotic palletizing, a placement is feasible only if the stack stays stable and the robot can reach the target pose and place the box without collision.

Many methods approximate the stability condition by a minimum support ratio~\cite{zhao2021online,chung2026palletfit}, by a check of the current box alone~\cite{xiong2024gopt} or by a simplified estimate of how the load passes to the boxes below~\cite{chung2026palletfit,zhao2022learningefficient,zhao2022learningpractically}, which can admit stacks that later collapse~\cite{gao2025stability,mazur2027standing}. A policy trained under such rules may prefer placements that the stack cannot hold.

Which placements the robot can execute depends on the stack the policy has built. A policy that ignores robot kinematics may choose non-executable placements or build a tall column that blocks access to the space behind.
Heuristic methods exclude placements that the robot cannot execute only at the current step and cannot account for the loss at later steps~\cite{wang2019stable}. Others check only the gripper and the box~\cite{zhu20243d}.
Learning-based packing policies can capture how a placement affects later ones~\cite{zhao2022learningefficient}, but they usually leave robot kinematics to execution rather than training~\citep{zhao2021online,chung2026palletfit,xiong2024gopt,zhao2022learningefficient}.
Some methods add heuristic rewards that keep space free for later arm motion~\citep{zhao2022learningpractically,yin2025learning,zhao2026deliberate}.
Such rewards compete with the utilization objective~\cite{zhao2026deliberate}, and the policy can still choose a placement that the robot cannot execute.
The method of~\cite{zhang2026copack} checks only gripper and box paths in training, and that of~\cite{xiong2024enhancing} does not describe the check method.

Beyond robot constraints, choosing a placement depends on how the policy represents the scene. A placement relates to the packed boxes and the free space. The placed box rests on or touches packed boxes, and its shape must fit the free space. A height map~\cite{zhao2021online} or a set of empty
maximal spaces~\citep{xiong2024gopt} represents the free space, and the packing configuration tree (PCT)~\cite{zhao2022learningefficient}
represents the packed boxes. None of them relates the current box at a placement to both the individual packed boxes and the free space.
The policy thus judges each placement from partial information, which can limit the volume utilization.

We hypothesize that the volume utilization rises when the policy relates each placement to the packed boxes, the free space and its contacts, and when the robot check acts during training rather than only at evaluation. To test this hypothesis, we propose Dual-Attention Reinforcement Learning for Packing \mbox{(\ours{})}.
During training and evaluation, the policy chooses only placements that keep the stack in static equilibrium and whose motion is executable.
\ours{} achieves the highest volume utilization on average over four datasets, and its placements cause no collapse or motion failure in simulation.
We present three technical components:
\begin{itemize}
\item \textbf{Dual cross-attention for using both the packed boxes and the free space:}
Each placement candidate is represented as the current box in the candidate pose.
One token of the candidate attends to the packed boxes, and another token attends to the boundary points of the free space.
The policy thus judges each candidate in the context of all packed boxes and the whole free space.

\item \textbf{Contact encoding for a closer look at the geometry around each candidate:}
Each face of a candidate is paired with the faces that touch or lie below that face, and their corner pairs are encoded.
The contact area and the empty volume below the candidate are computed from the same corner pairs, so the encoding can capture both.

\item \textbf{Palletizing-specific solution of the stability and robot conditions:} The stability check evaluates the static equilibrium and tilt stability of the boxes connected to the current box, and the robot check solves the inverse kinematics in a closed form specific to palletizing.

\end{itemize}

\section{Problem Formulation}\label{sec:problem}

\subsection{Packing Problem}\label{sec:problem:env}
The container is the axis-aligned region $[0,L]\times[0,W]\times[0,H]$. Boxes arrive as a sequence $\sigma=(1,2,\dots)$; box $i$ is a cuboid with dimensions
$(l_i,w_i,h_i)\in\R_{>0}^3$ and mass $m_i>0$. Each box is placed in an orientation $o$ from the set $\cO$ of allowed axis-aligned orientations. Its extents along the $x$, $y$ and $z$
axes are then $(\tilde l_i,\tilde w_i,\tilde h_i)$.
The packed set $\mathcal{I}_t$ contains the boxes placed before step $t$. Box
$i\in\mathcal{I}_t$ has orientation $o_i$ and minimum corner $(x_i,y_i,z_i)$, and occupies the region
$\Omega_i=[x_i,x_i{+}\tilde l_i]\times[y_i,y_i{+}\tilde w_i]\times[z_i,z_i{+}\tilde h_i]$. Each packed box lies inside the container, $\Omega_i\subseteq[0,L]\times[0,W]\times[0,H]$, and no two packed boxes overlap, $\operatorname{int}\Omega_i\cap\operatorname{int}\Omega_j=\emptyset$ for $i\neq j$. The final volume utilization is
\begin{equation}
  U(\tau)=\frac{1}{LWH}\sum_{i\in\mathcal{I}_{t_{\mathrm{end}}}}l_iw_ih_i ,
  \label{eq:util}
\end{equation}
where $t_{\mathrm{end}}$ is the terminal step of trajectory $\tau$.

\subsection{Sequential Decision Formulation}\label{sec:problem:mdp}
We cast online packing as a Markov decision process. The state $s_t=(\mathcal{I}_t,i_t)$ consists of the packed set
$\mathcal{I}_t$ and the current box $i_t$ with its dimensions and mass. The action set $\mathcal{A}_t$ contains the actions
$a_t=(o,x,y)$ that place the current box inside the container, in orientation $o$ with its minimum corner at
the horizontal position $(x,y)$ and at the height $z(a_t)$ of the stack below its footprint. The transition reveals only the next box, so the problem is strictly online. The episode ends when the box sequence $\sigma$ ends
or no placement can be chosen. The reward is the packed
volume fraction scaled by $\lambda$,
\begin{equation}
  r_t=\lambda\,\frac{l_{i_t}w_{i_t}h_{i_t}}{LWH}.
  \label{eq:reward}
\end{equation}
We seek a policy $\pi$ that maximizes the expected return
\begin{equation}
  J(\pi)=\mathbb{E}_{\sigma,\pi}\Big[\sum_{t=0}^{t_{\mathrm{end}}-1}r_t\Big]=\lambda\,\mathbb{E}[U(\tau)],
  \label{eq:return}
\end{equation}
which is the expected final volume utilization up to $\lambda$.

\begin{figure*}[!t]
\centering
\begin{minipage}[b]{1.642in}\centering
\includegraphics{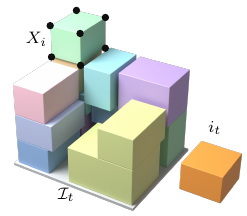}\par\vspace{-2pt}
{\footnotesize(a)}\par\vspace{4pt}
\includegraphics{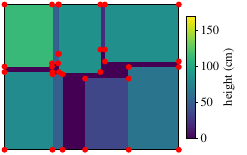}\par\vspace{-2pt}
{\footnotesize(b)}
\end{minipage}\hfill
\begin{minipage}[b]{1.822in}\centering
\includegraphics{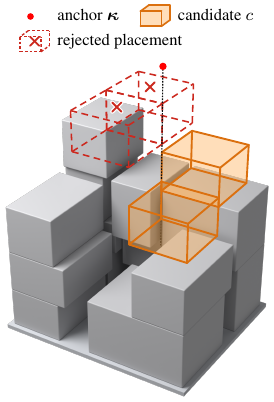}\par\vspace{-2pt}
{\footnotesize(c)}
\end{minipage}\hfill
\begin{minipage}[b]{1.869in}\centering
\includegraphics{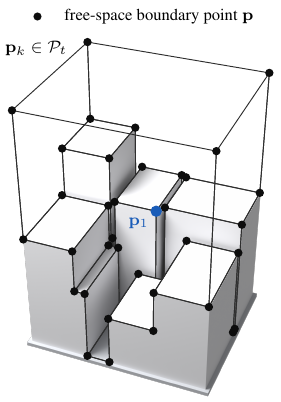}\par\vspace{-2pt}
{\footnotesize(d)}
\end{minipage}\hfill
\begin{minipage}[b]{1.567in}\centering
\includegraphics{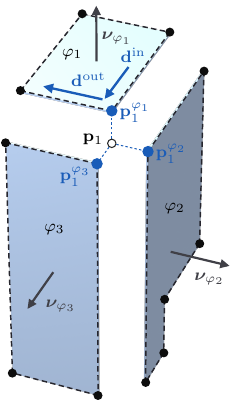}\par\vspace{-2pt}
{\footnotesize(e)}
\end{minipage}
\vspace{-4pt}
\caption{Candidate generation and scene representation. (a)~Packed
boxes~$\mathcal{I}_t$, with the vertices~$X_i$ of one box, and the current box~$i_t$ (orange). (b)~Anchors~$\boldsymbol{\kappa}\in\mathcal{K}_t$ at the corners of equal-height regions in the top view.
(c)~Placements of the current box~$i_t$ in one orientation~$o$, each with a different bottom corner~$\mathbf{b}\in\mathcal{B}_o$ at the same anchor~$\boldsymbol{\kappa}$.
(d)~Free-space boundary points~$\mathcal{P}_t$ and edges.
The point~$\mathbf{p}_1$ used in (e) is blue. (e)~The three
faces~$\varphi_k$ that share~$\mathbf{p}_1$, pulled apart along their normals~$\boldsymbol{\nu}_{\varphi_k}$. Each face has its own corner~$\mathbf{p}_1^{\varphi_k}$
at~$\mathbf{p}_1$.
The blue arrows~$\mathbf{d}^{\mathrm{in}}$ and~$\mathbf{d}^{\mathrm{out}}$ show the edge directions at the corner of the top face.}
\label{fig:scene}
\vspace{-5pt}
\end{figure*}
\begin{figure*}[!t]
\centering
\includegraphics[width=\textwidth]{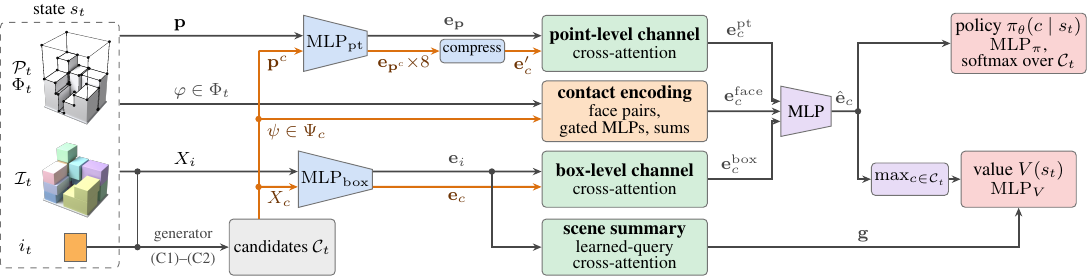}
\caption{Network of \ours{}. The candidates~$\mathcal{C}_t$ are generated from~$s_t$. Each candidate attends to the packed boxes and to the free-space boundary points, and the pairs of its faces with the faces of the scene are encoded. The fused tokens feed the policy~$\pi_\theta$ and the value~$V$.}
\label{fig:arch}
\vspace{-10pt}
\end{figure*}

\subsection{Constraints}\label{sec:problem:constraints}
An action $a_t\in\mathcal{A}_t$ is \emph{admissible} if the action satisfies the constraints below. All constraints are hard, so only admissible actions can be chosen. The condition (C1) applies when stability is checked, and (C2) applies when the
robot is considered.

\noindent\textbf{(C1) Global static equilibrium.} We use the contact-force formulation~\cite{oliveira2021container} for rigid boxes of uniform density.
Each support contact is the rectangle where a box rests on a lower box or the floor. The assembly is the set of boxes connected to the current box through support contacts. The weight of the current box propagates through the assembly, so lower boxes can lose equilibrium. Vertical forces $F_{\mathbf{q}}\ge0$, in mass units, act at the contact corners $\mathbf{q}\in\R^2$. Let $\mathcal{Q}^{\downarrow}_i$ be the corners of the contacts that
support box $i$, and $\mathcal{Q}^{\uparrow}_i$ those where $i$ supports another box. Let
$\bar{\mathbf{x}}_i$ be the horizontal center of mass (CoM) of box $i$. Every box $i$ of the assembly must satisfy
\begin{align}
  \textstyle\sum_{\mathbf{q}\in\mathcal{Q}^{\downarrow}_i} F_{\mathbf{q}} &= m_i+\textstyle\sum_{\mathbf{q}\in\mathcal{Q}^{\uparrow}_i} F_{\mathbf{q}},
  \label{eq:force}\\
  \textstyle\sum_{\mathbf{q}\in\mathcal{Q}^{\downarrow}_i} F_{\mathbf{q}}(\mathbf{q}-\bar{\mathbf{x}}_i)
  &= \textstyle\sum_{\mathbf{q}\in\mathcal{Q}^{\uparrow}_i} F_{\mathbf{q}}(\mathbf{q}-\bar{\mathbf{x}}_i).
  \label{eq:moment}
\end{align}
The center of pressure (CoP) of box $i$ is the mean of the corners in $\mathcal{Q}^{\downarrow}_i$ weighted by their forces. With nonnegative forces, (C1) requires the CoP to lie in the convex hull of $\mathcal{Q}^{\downarrow}_i$.

\noindent\textbf{(C2) Robot motion feasibility.} Planned as in execution, the placement motion of the robot must stay within the joint limits and free of collision with the
packed boxes and the work cell.

\section{Method}\label{sec:method}

Algorithm~\ref{alg:step} and Fig.~\ref{fig:arch} show one decision step of \ours{}. A candidate generator places the
current box at the corners of the stack in the top view and keeps the stable and executable placements as the
candidates (Section~\ref{sec:method:candidates}, \mbox{lines~\ref{alg:anchors}--\ref{alg:add}}). Each candidate then attends to the packed
boxes and the free space, and the pairs of its faces with the faces that touch or lie below those faces are encoded
(Sections~\ref{sec:method:tokens}--\ref{sec:method:local}). The policy scores the candidates
(Section~\ref{sec:method:heads}, line~\ref{alg:choose}).

\subsection{Candidate Generation}\label{sec:method:candidates}

\noindent\textbf{Anchors.} Anchors are the points over which a bottom corner of the current box is placed. The anchor set~$\mathcal{K}_t$ contains the anchors~$\boldsymbol{\kappa}$ at the
corners of the equal-height regions in the top view, including the container
corners, as shown in Fig.~\ref{fig:scene}(b).

\noindent\textbf{Candidates.} For each orientation $o\in\cO$ of the current box and each anchor
$\boldsymbol{\kappa}\in\mathcal{K}_t$, each bottom corner $\mathbf{b}\in\mathcal{B}_o$ is placed over $\boldsymbol{\kappa}$ once, as shown in Fig.~\ref{fig:scene}(c).
Each placement has the action $a=(o,x,y)$ and the height $z(a)$. The stable and executable placements are the candidates and form $\cC_t$.

\begin{algorithm}[t]
\caption{One decision step of \ours{}}\label{alg:step}
\algrenewcommand\algorithmicthen{}
\begin{algorithmic}[1]
\Require packed set $\mathcal{I}_t$, current box $i_t$, policy $\pi_\theta$
\State \label{alg:anchors}compute the anchor set $\mathcal{K}_t$ of the stack
\State candidates $\cC_t\gets\emptyset$
\For{$o\in\cO$, $\boldsymbol{\kappa}\in\mathcal{K}_t$, $\mathbf{b}\in\mathcal{B}_o$}
  \State $a\gets(o,x,y)$ such that $\mathbf{b}$ lies over $\boldsymbol{\kappa}$
  \If{$a\in\mathcal{A}_t$ \textbf{and} (no stability check \textbf{or} $\chi_{\mathrm{eq}}(\mathcal{I}_t,a)=1$)}
     \If{robot not considered \textbf{or} $\chi_{\mathrm{robot}}(\mathcal{I}_t,a)=1$}
        \State \label{alg:add}$\cC_t\gets\cC_t\cup\{(a,z(a))\}$
     \EndIf
  \EndIf
\EndFor
\If{$\cC_t=\emptyset$} \Return terminate \EndIf
\State \label{alg:choose}$c^\star\sim\pi_\theta(\cdot\mid s_t)$, or $\arg\max_c\pi_\theta(c\mid s_t)$ in evaluation
\State place $c^\star$; update $\mathcal{I}_{t+1}$
\end{algorithmic}
\makeatletter\gdef\@fs@pre{\begingroup\normalcolor\hrule height.8pt depth0pt \kern2pt}\gdef\@fs@post{\kern2pt\hrule\relax\endgroup\vskip-10pt}\makeatother
\end{algorithm}

\noindent\textbf{Stability check {\boldmath$\chi_{\mathrm{eq}}$}.} Beyond (C1), the check considers tipping~\cite{oliveira2021comparing} under a slight stack tilt. The common CoM of box $i$ and the boxes stacked on $i$ lies a height $\zeta_i$ above the bottom face of $i$. For a tilt angle
$\omega$, the convex hull of $\mathcal{Q}^{\downarrow}_i$ is shrunk on every side by
$\zeta_i\tan\omega$. The check tests whether the CoP of box $i$ lies in this region $\mathcal{H}^{\omega}_i$. For
each edge of $\mathcal{H}^{\omega}_i$ with outward unit normal $\mathbf{n}$ and offset $\mu$, this condition is linear in the forces,
\begin{equation}
  \textstyle\sum_{\mathbf{q}\in\mathcal{Q}^{\downarrow}_i} F_{\mathbf{q}}\,(\mathbf{n}^\top\mathbf{q}-\mu)\le 0.
  \label{eq:margin}
\end{equation}
We check \mbox{\eqref{eq:force}--\eqref{eq:margin}} for each placement in three steps.
1) Placed on top, the current box carries no load, so its CoP coincides with its CoM. If
$\bar{\mathbf{x}}_{i_t}$ lies outside $\mathcal{H}^{\omega}_{i_t}$, the placement is rejected. 2) A box added on top changes the forces only within its assembly, which is found by traversing contacts from the current box. The other boxes have already passed the check. 3) The forces are estimated by nonnegative least squares.
If the estimate satisfies \mbox{\eqref{eq:force}--\eqref{eq:margin}} up to rounding error, the placement is accepted. Otherwise HiGHS~\cite{huangfu2018parallelizing}
solves the linear program. The stability check $\chi_{\mathrm{eq}}(\mathcal{I}_t,a)$ equals one if and only if
\mbox{\eqref{eq:force}--\eqref{eq:margin}} are feasible over the assembly.

\noindent\textbf{Robot check {\boldmath$\chi_{\mathrm{robot}}$}.} In addition to (C2), the check keeps a side gap around the descending box. The side
neighbors of a placement are the adjacent packed boxes, and an execution error may make the descending box hit them. Along each horizontal
axis, the gaps to the side neighbors sum to at least a side
gap $\delta$, so that the descending box stays at least $\delta/2$ from them. We check these
conditions in three steps. 1) The gripper holds the box at one of several grasps on
its top face, lowers the box vertically at least $\delta/2$ away from each side neighbor and then slides the box to the release pose above its resting place.
2) The tool points down, so one wrist joint stays fixed and another, the pitch joint, keeps the tool vertical about an axis parallel to the axes of joints 2 and 3. The point $\mathbf{w}=\mathbf{p}_{\mathrm{tool}}+d\,\hat{\mathbf{z}}$, a height $d$ above the tool tip $\mathbf{p}_{\mathrm{tool}}$ with the upward unit vector $\hat{\mathbf{z}}$, is level with the pitch joint at a fixed horizontal offset, zero when the wrist axes meet at one point.
The first three joints place $\mathbf{w}$ as a planar two-link arm,
\begingroup\allowdisplaybreaks[1]\begin{align}
  \theta_1&=\operatorname{atan2}(w_y,w_x)-\operatorname{atan2}(\ell,\rho),\label{eq:ik1}\\
  \sin(\beta-\theta_3)&=\frac{X^2+Z^2-a_2^2-a_3^2}{2a_2a_3},\label{eq:ik3}\\
  \theta_2&=\operatorname{atan2}(AX-BZ,\,BX+AZ)-\gamma,\label{eq:ik2}
\end{align}\endgroup
where $k\in\{0,1\}$ selects the front or the back of the base, $\rho=(-1)^k\sqrt{w_x^2+w_y^2-\ell^2}$ and $\ell$ is the offset of $\mathbf{w}$ across the plane of the arm. Relative to the shoulder with offset $a_1$ and height $d_1$,
$\mathbf{w}$ lies at $X=\rho-a_1$ and $Z=w_z-d_1$, where $a_1$ also counts the offset of $\mathbf{w}$ along the plane. At $\theta_2=\theta_3=0$, the upper arm of length $a_2$ is at $\gamma$ from the vertical, and the forearm of length $a_3$ is at
$\beta-\gamma$ above the horizontal, which give $A=a_2+a_3\sin(\beta-\theta_3)$ and $B=a_3\cos(\beta-\theta_3)$. The two roots of \eqref{eq:ik3} are
the elbow branches, so a pose has at most four branches. The pitch joint cancels the pitch $\theta_2+\theta_3$ of the arm, and $\theta_6$ cancels $\theta_1$ so that the box has the yaw $\alpha$. A joint that turns the other way flips the sign of its angle. 3) At regular intervals along the motion, \eqref{eq:ik1}--\eqref{eq:ik2} are
evaluated on the branch of the release pose, and the joints stay within their limits. The gripper, the held box and spheres
covering the arm links stay free of collision.
The robot check $\chi_{\mathrm{robot}}(\mathcal{I}_t,a)$ equals one if and only if some grasp and some branch pass all three steps.

\subsection{Scene and Candidate Representation}\label{sec:method:tokens}
All coordinates are normalized so that the container maps to $[-1,1]^3$.
The scene and each candidate are given as boxes, points and faces in these coordinates.

\noindent\textbf{Boxes.} Each packed box $i\in\mathcal{I}_t$ is given by its vertex matrix $X_i\in\R^{8\times3}$, whose rows are its eight
vertices, as shown in Fig.~\ref{fig:scene}(a). A candidate $c$ is the oriented box that $i_t$ would occupy, with vertex matrix
$X_c$ defined likewise.

\noindent\textbf{Points.} The free space is the part of the container above the stack, and its boundary consists of axis-aligned
polygons. The free-space boundary points $\mathcal{P}_t=\{\mathbf{p}_1,\mathbf{p}_2,\dots\}\subset\R^3$ are the corners of this boundary,
as shown in Fig.~\ref{fig:scene}(d). The points of a candidate $c$ are its eight vertices $\mathbf{p}^c$, the rows of~$X_c$.

\noindent\textbf{Faces.} The faces~$\Phi_t$ are the edge-connected maximal planar pieces of the free-space \mbox{boundary} except the open top at height~$H$. Each face~$\varphi$ is given
by its normal $\bm{\nu}_{\varphi}$ pointing into the free space and its corners in
cyclic order. The corner of
$\varphi$ at a point $\mathbf{p}\in\mathcal{P}_t$ is $\mathbf{p}^{\varphi}$, as shown in Fig.~\ref{fig:scene}(e), so a point shared by several faces is a
separate corner of each. Each corner also carries the incoming and outgoing edge directions $\mathbf{d}^{\mathrm{in}}_{\mathbf{p}}$ and
$\mathbf{d}^{\mathrm{out}}_{\mathbf{p}}$ of its face, and $\mathbf{p}\in\varphi$ denotes $\mathbf{p}^{\varphi}$. The six faces $\psi\in\Psi_c$ of a candidate $c$ are given likewise.

\begin{table*}[tbp]
\centering
\caption{Results of the Math and Physics modes.}
\label{tab:results}
\vspace{-5pt}
\begin{threeparttable}
\setlength{\tabcolsep}{2.4pt}
\scriptsize
\begin{tabular}{lcccccccccccccccccccc}
\toprule
 & \multicolumn{8}{c}{Math} & \multicolumn{12}{c}{Physics} \\
\cmidrule(lr){2-9}\cmidrule(lr){10-21}
 & \multicolumn{2}{c}{Repetitive} & \multicolumn{2}{c}{Diverse} & \multicolumn{2}{c}{Long Board} & \multicolumn{2}{c}{RS} & \multicolumn{3}{c}{Repetitive} & \multicolumn{3}{c}{Diverse} & \multicolumn{3}{c}{Long Board} & \multicolumn{3}{c}{RS} \\
\cmidrule(lr){2-3}\cmidrule(lr){4-5}\cmidrule(lr){6-7}\cmidrule(lr){8-9}\cmidrule(lr){10-12}\cmidrule(lr){13-15}\cmidrule(lr){16-18}\cmidrule(lr){19-21}
Method & $U$\,$\uparrow$ & $|\mathcal{I}|$\,$\uparrow$ & $U$\,$\uparrow$ & $|\mathcal{I}|$\,$\uparrow$ & $U$\,$\uparrow$ & $|\mathcal{I}|$\,$\uparrow$ & $U$\,$\uparrow$ & $|\mathcal{I}|$\,$\uparrow$ & $U$\,$\uparrow$ & $|\mathcal{I}|$\,$\uparrow$ & Coll.\,$\downarrow$ & $U$\,$\uparrow$ & $|\mathcal{I}|$\,$\uparrow$ & Coll.\,$\downarrow$ & $U$\,$\uparrow$ & $|\mathcal{I}|$\,$\uparrow$ & Coll.\,$\downarrow$ & $U$\,$\uparrow$ & $|\mathcal{I}|$\,$\uparrow$ & Coll.\,$\downarrow$ \\
\midrule
DBL~\cite{karabulut2004hybrid} & 60.66 & 58.7 & 53.74 & 21.1 & 52.18 & 29.8 & 63.62 & 25.0 & 42.09 & 39.0 & 80.5 & 26.26 & 10.1 & 96.5 & \textbf{43.00} & \textbf{24.4} & 54.5 & 50.60 & 19.8 & 58.0 \\
HM~\cite{wang2019stable} & 50.37 & 49.5 & 44.83 & 17.7 & 34.47 & 19.8 & 60.38 & 23.8 & 48.54 & 47.3 & 31.0 & 36.52 & 14.5 & 64.0 & 31.36 & 17.9 & 45.5 & 56.85 & 22.4 & 23.0 \\
\midrule
PCT~\cite{zhao2022learningefficient} & 65.77 & 63.0 & 67.81 & 26.4 & \underline{57.65} & \underline{32.9} & 76.82 & 29.6 & 33.00 & 29.3 & 94.0 & 57.41 & 22.5 & 28.5 & 29.02 & 16.9 & \textbf{0.0} & 74.96 & 28.8 & \textbf{0.0} \\
TAP-Net++~\cite{xu2023neural} & 57.44 & 55.8 & 61.97 & 24.2 & 54.06 & 30.9 & 73.62 & 28.4 & 55.38 & 53.2 & \textbf{0.0} & 32.98 & 13.3 & \textbf{0.0} & 9.77 & 5.9 & \textbf{0.0} & 58.24 & 22.9 & \textbf{0.0} \\
AR2L~\cite{pan2023adjustable} & \underline{67.99} & \underline{65.1} & 66.66 & 25.9 & 56.76 & 32.4 & 78.77 & 30.2 & \underline{63.18} & \underline{60.2} & 7.5 & \underline{60.02} & \underline{23.4} & \textbf{0.0} & 23.18 & 13.4 & 0.5 & \underline{75.16} & \underline{28.9} & \textbf{0.0} \\
GOPT~\cite{xiong2024gopt} & 64.84 & 62.1 & \underline{68.92} & \underline{26.8} & 55.68 & 31.8 & \underline{79.09} & \underline{30.3} & 51.90 & 48.8 & 37.0 & 57.15 & 22.4 & 22.0 & 27.20 & 15.7 & 20.0 & 74.71 & 28.7 & 1.5 \\
\textbf{\ours{} (ours)} & \textbf{72.09} & \textbf{68.4} & \textbf{71.14} & \textbf{27.7} & \textbf{58.38} & \textbf{33.3} & \textbf{81.92} & \textbf{31.4} & \textbf{69.29} & \textbf{65.3} & \textbf{0.0} & \textbf{65.81} & \textbf{25.7} & \textbf{0.0} & \underline{40.46} & \underline{23.2} & \textbf{0.0} & \textbf{79.45} & \textbf{30.2} & \textbf{0.0} \\
\bottomrule
\end{tabular}
\begin{tablenotes}[flushleft]\scriptsize
\item $U$, mean volume utilization (\%) of Eq.~\eqref{eq:util}. $|\mathcal{I}|$, mean number of packed boxes. Coll., collapse rate (\%). Bold, best. Underline, second best unless the best is tied.
\end{tablenotes}
\end{threeparttable}
\vspace{-10pt}
\end{table*}
\subsection{Dual Cross-Attention}\label{sec:method:dual}
\begin{figure}[!t]
\centering
\begin{minipage}[b]{1.696in}\centering
\includegraphics{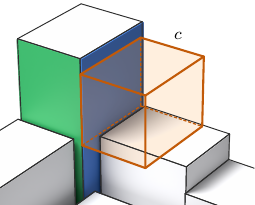}\par\vspace{-2pt}
{\footnotesize(a)}
\end{minipage}\hfill
\begin{minipage}[b]{1.731in}\centering
\includegraphics{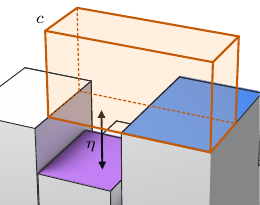}\par\vspace{-2pt}
{\footnotesize(b)}
\end{minipage}
\vspace{-4pt}
\caption{Face pairs of candidates (orange edges) with abutting (blue), flush (green) and below (purple) faces. (a)~Side faces. (b)~Bottom face, with depth~$\eta$.}
\label{fig:pairs}
\vspace{-10pt}
\end{figure}

The box-level and point-level channels relate a candidate to the whole scene, as shown in
Fig.~\ref{fig:arch}. Shared multilayer perceptrons (MLPs) encode each packed box $i$ and each free-space boundary point $\mathbf{p}$,
$\mathbf{e}_i=\mathrm{MLP}_{\mathrm{box}}(\operatorname{vec}X_i)\in\R^{256}$ and $\mathbf{e}_\mathbf{p}=\mathrm{MLP}_{\mathrm{pt}}(\mathbf{p})\in\R^{128}$.
A candidate $c$ is encoded \emph{with the same two encoders}, as a box token $\mathbf{e}_c=\mathrm{MLP}_{\mathrm{box}}(\operatorname{vec}X_c)$ and as
a point token $\mathbf{e}'_c\in\R^{128}$ compressed from its eight vertex tokens $\mathbf{e}_{\mathbf{p}^c}=\mathrm{MLP}_{\mathrm{pt}}(\mathbf{p}^c)$ in a fixed
order. In cross-attention (CA) layers~\cite{vaswani2017attention}, the box token attends to the packed boxes and the point token
to the free-space boundary points, $\mathbf{e}^{\mathrm{box}}_c=\mathrm{CA}(\mathbf{e}_c;\{\mathbf{e}_i\}_{i\in\mathcal{I}_t})$ and $\mathbf{e}^{\mathrm{pt}}_c=\mathrm{CA}(\mathbf{e}'_c;\{\mathbf{e}_\mathbf{p}\}_{\mathbf{p}\in\mathcal{P}_t})$.

\subsection{Contact Encoding}\label{sec:method:local}
The contact encoding complements the two attention channels with a closer look at the geometry around each candidate.

\noindent\textbf{Face pairs.}
Each face $\psi\in\Psi_c$ is paired with the faces \mbox{$\varphi\in\Phi_{\psi}\subseteq\Phi_t$} that meet one of three cases, as shown in Fig.~\ref{fig:pairs}.
\begin{itemize}
\item \emph{Abutting.} The normals are opposite, the two faces lie in one plane, and their overlap
has positive area.
\item \emph{Flush.} The normals are equal, the two faces lie in one plane, and they share an edge of
positive length.
\item \emph{Below.} The normals are opposite, the bottom face of the candidate lies strictly above the other face, and their overlap in the top view has positive area.
\end{itemize}

\noindent\textbf{Pair encoding.} The overlap area of $\psi$ and $\varphi$, projected along their normals, is a signed sum over the pairs of a corner $\mathbf{p}$ of $\psi$ and a corner $\mathbf{p}'$ of $\varphi$~\cite{wang2007shape},
\begin{align}
  |\psi\cap\varphi|&=\textstyle\sum_{\mathbf{p}\in\psi}\sum_{\mathbf{p}'\in\varphi}\operatorname{sgn}(\mathbf{p})\operatorname{sgn}(\mathbf{p}')\nonumber\\
  &\qquad\times(p'_u-p_u)_+\,(p'_v-p_v)_+,
  \label{eq:overlap}
\end{align}
where $u$ and $v$ are the in-plane axes, $\operatorname{sgn}(\cdot)\in\{\pm1\}$ follows from the edge directions and the normal, and $(\cdot)_+=\max(\cdot,0)$. A gated MLP~\cite{dauphin2017language,shazeer2020glu} gates one projection of its input by another, so summed
outputs can capture overlap areas, shared edge lengths and volumes. A pair is thus encoded as in Deep Sets~\cite{zaheer2017deep} by summing a gated
MLP over the same corner pairs,
\begin{align}
  \mathbf{e}_{\psi\varphi}&=\textstyle\sum_{\mathbf{p}\in\psi}\sum_{\mathbf{p}'\in\varphi}\mathrm{GatedMLP}_{\mathrm{corner}}\big([\mathbf{p}'{-}\mathbf{p};\bm{\nu}_{\psi};\bm{\nu}_{\varphi};\nonumber\\
  &\qquad\mathbf{d}^{\mathrm{in}}_{\mathbf{p}};\mathbf{d}^{\mathrm{out}}_{\mathbf{p}};\mathbf{d}^{\mathrm{in}}_{\mathbf{p}'};\mathbf{d}^{\mathrm{out}}_{\mathbf{p}'}]\big).
\end{align}
The empty volume below the bottom face is the sum of \mbox{$|\psi\cap\varphi|\,\eta_{\psi\varphi}$} over the below pairs, where
$\eta_{\psi\varphi}=\bm{\nu}_{\psi}^\top(\mathbf{p}'-\mathbf{p})$ is the distance between the two planes, as shown in Fig.~\ref{fig:pairs}(b), and zero for
abutting and flush pairs. Each face token is built as in Deep Sets from the sum of the encoded pairs over~$\Phi_\psi$,
\begin{align}
  \mathbf{e}_{c,\psi}&=\mathrm{MLP}_{\mathrm{face}}\Big(\Big[\textstyle\sum_{\varphi\in\Phi_\psi}\mathrm{GatedMLP}_{\mathrm{pair}}\big([\mathbf{e}_{\psi\varphi};\eta_{\psi\varphi}]\big);\nonumber\\
  &\qquad\mathbf{p}^{\min}_{\psi};\mathbf{p}^{\max}_{\psi};\bm{\nu}_{\psi}\Big]\Big)\in\R^{128},
\end{align}
where $\mathbf{p}^{\min}_{\psi}$ and $\mathbf{p}^{\max}_{\psi}$ are the componentwise bounds of the corners of $\psi$. The normals and
$\eta_{\psi\varphi}$ determine the kind of a pair, so all three kinds share the gated MLPs. The face tokens $\mathbf{e}_{c,\psi}$ of all $\psi\in\Psi_c$
are compressed into $\mathbf{e}^{\mathrm{face}}_c\in\R^{256}$.

\subsection{Policy and Value}\label{sec:method:heads}
The outputs of the two channels and the contact encoding are joined by an MLP, $\hat{\mathbf{e}}_c=\mathrm{MLP}([\mathbf{e}^{\mathrm{box}}_c;\mathbf{e}^{\mathrm{pt}}_c;\mathbf{e}^{\mathrm{face}}_c])\in\R^{256}$.
The policy is a softmax over $\cC_t$,
\begin{equation}
  \pi_\theta(c\mid s_t)=\frac{\exp\mathrm{MLP}_\pi(\hat{\mathbf{e}}_c)}{\sum_{c'\in\cC_t}\exp\mathrm{MLP}_\pi(\hat{\mathbf{e}}_{c'})}.
\end{equation}
A learned query cross-attends to the box tokens $\{\mathbf{e}_i\}$ and yields a scene summary $\mathbf{g}\in\R^{256}$.
The value function
\mbox{$V(s_t)=\mathrm{MLP}_V([\mathbf{g};\max_{c\in\cC_t}\hat{\mathbf{e}}_c])$} shares all
encoders with $\pi_\theta$.

\section{Experiments}\label{sec:exp}

\begin{figure}[!t]
\centering
\begin{minipage}[b]{1.548in}\centering
\includegraphics[width=\linewidth]{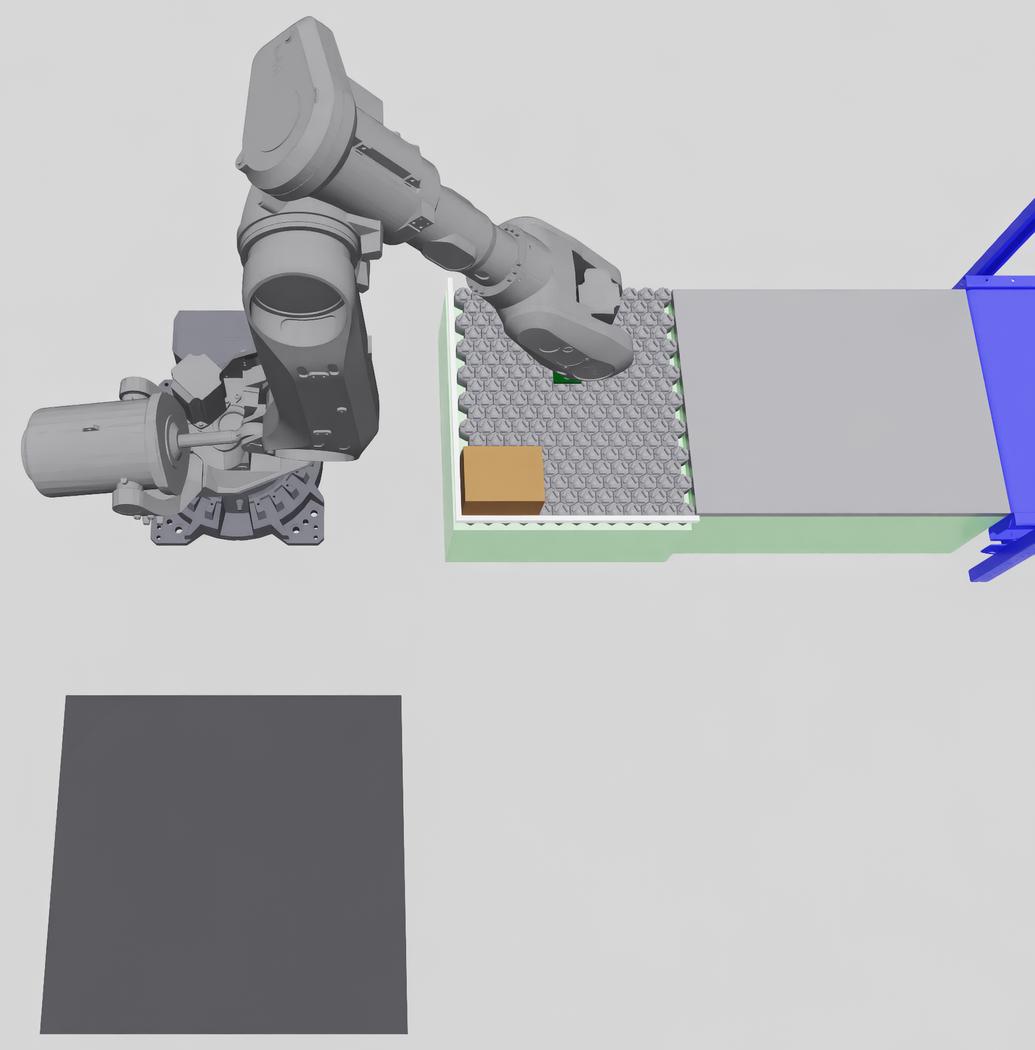}\par\vspace{-2pt}
{\footnotesize(a)}
\end{minipage}\hspace{0.06in}
\begin{minipage}[b]{1.548in}\centering
\includegraphics[width=\linewidth]{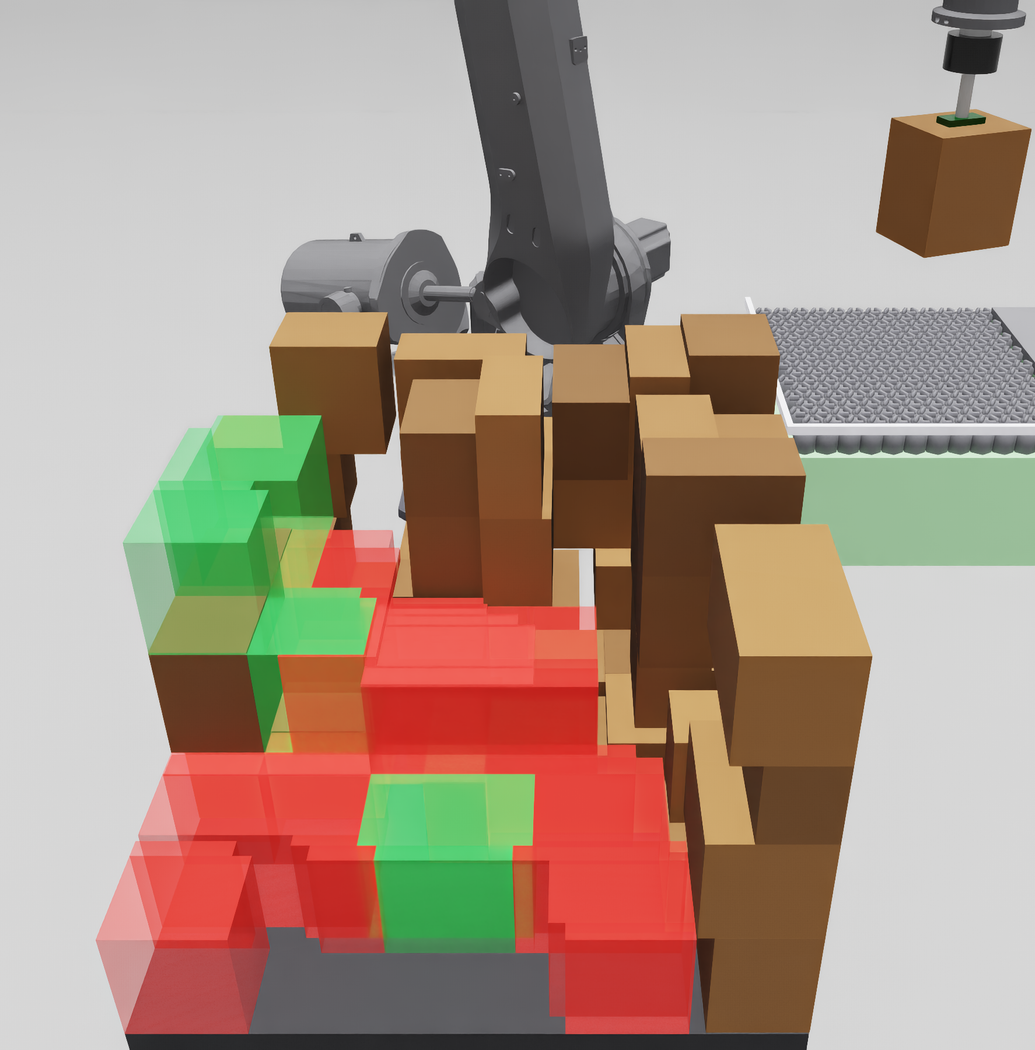}\par\vspace{-2pt}
{\footnotesize(b)}
\end{minipage}
\vspace{-6pt}
\caption{Robot cell in simulation. (a) Layout of the cell. (b) Example of blocked placements. Placements pass (green) or fail
(red) the robot check.}\label{fig:robotcell}
\end{figure}
\begin{table}[t]
\centering
\caption{Results of the robot check on Repetitive.}
\label{tab:robot}
\vspace{-5pt}
\begin{threeparttable}
\setlength{\tabcolsep}{5pt}
\footnotesize
\begin{tabular*}{\columnwidth}{@{\extracolsep{\fill}}cccccccc}
\toprule
\multicolumn{2}{c}{$\chi_{\mathrm{robot}}$} & \multicolumn{4}{c}{Execution (30 ep.)} & \multicolumn{2}{c}{Math (1{,}000 ep.)} \\
\cmidrule(lr){1-2}\cmidrule(lr){3-6}\cmidrule(lr){7-8}
Train. & Eval. & $U$\,$\uparrow$ & $|\mathcal{I}|$\,$\uparrow$ & Coll.\,$\downarrow$ & Fail.\,$\downarrow$ & $U$\,$\uparrow$ & $|\mathcal{I}|$\,$\uparrow$ \\
\midrule
$\times$ & $\times$ & 8.49 & 7.5 & \textbf{0.0} & 100.0 & \textbf{69.27} & \textbf{66.2} \\
$\times$ & $\checkmark$ & 61.45 & 62.4 & \textbf{0.0} & \textbf{0.0} & 62.62 & 59.9 \\
$\checkmark$ & $\checkmark$ & \textbf{66.15} & \textbf{66.4} & \textbf{0.0} & \textbf{0.0} & 66.91 & 64.1 \\
\bottomrule
\end{tabular*}
\begin{tablenotes}[flushleft]\footnotesize
\item ep., episodes. Fail., motion failure rate (\%). Other columns as in Table~\ref{tab:results}.
\end{tablenotes}
\end{threeparttable}
\vspace{-5pt}
\end{table}
\subsection{Experimental Design}\label{sec:exp:design}

\noindent\textbf{Setup.} We use the RS benchmark~\cite{zhao2021online,zhao2022learningefficient}, which samples each edge
from $\{1,\dots,5\}$ in a $10^3$ container, and the Repetitive, Diverse and Long Board datasets of
RoboBPP~\cite{wang2025robobpp} with 80 boxes per episode. Every box stays
upright with two orientations ($|\cO|{=}2$). The RoboBPP test data are private, so we hold out the last 20\% of the
Repetitive records and draw the test sequences of the other datasets from a separate seed stream. We evaluate in the three
modes of RoboBPP. Math evaluates the placements by geometry alone, Physics simulates the packed boxes in Isaac Sim and Execution also simulates the robot placing each box in the cell of Fig.~\ref{fig:robotcell}(a), with an ABB IRB 6700 as in RoboBPP.
The stability check uses $\omega=2^\circ$, and the robot check uses $\delta=20$\,mm and evaluates the motion every 1\,cm. In Physics and Execution, an episode ends before the
box that causes its first collapse. In Execution, an episode also ends at its first motion failure.

\noindent\textbf{Baselines.} We compare with the heuristics DBL~\cite{karabulut2004hybrid} and HM~\cite{wang2019stable}
and the learning methods PCT, TAP-Net++~\cite{xu2023neural}, AR2L~\cite{pan2023adjustable} and
GOPT~\cite{xiong2024gopt}. Each baseline runs the public implementation of its authors, PCT or RoboBPP, keeping its hyperparameters and candidate generation and adapting only the constants
of the container and the box set. In Physics, each baseline applies the stability rule of that implementation, if any. The box sequences, orientations and
termination are shared. All learning methods act greedily during evaluation.

\noindent\textbf{Training.} \ours{} is trained for $3{,}000$ updates ($24.6$M steps) with proximal policy optimization (PPO)~\cite{schulman2017proximal}, generalized advantage estimation (GAE)~\cite{schulman2015high} and $\gamma{=}1$ as in Eq.~\eqref{eq:return}. The learning rate decays to zero, and the entropy coefficient rises when the entropy falls below 10\% of its maximum.

\subsection{Results}\label{sec:exp:results}

Table~\ref{tab:results} compares all methods in Math without stability rules over 1{,}000 test sequences per RoboBPP dataset and 5{,}000 for RS, and in Physics over the first 200 of each, where \ours{} applies (C1). Each learning method is trained for each mode. \ours{} has the highest $U$ and $|\mathcal{I}|$ on every dataset in Math and on average over the four datasets in Physics. No placement chosen with the stability check causes a collapse. Table~\ref{tab:robot} varies where \ours{} applies (C2) on Repetitive, with (C1) applied. No placement chosen with the robot check causes a motion failure. Without the robot check, motion failures end the episodes early, and training with the check reaches a higher $U$ than checking only at evaluation.

\section{Conclusion}\label{sec:conclusion}

We presented \ours{} for online 3D-BPP in robotic palletizing. The stability and robot checks build on the
conditions themselves and are specialized to palletizing. The policy relates each candidate to the packed boxes,
the free space and the faces that touch or lie below the candidate. \ours{} had
the highest volume utilization on average over four datasets, and its placements caused no collapse or motion failure in simulation.
A limitation is that boxes are only placed on top of the stack and the stability check assumes rigid boxes of uniform density.
Future work extends \ours{} to deformable boxes and to semi-online packing.

\bibliographystyle{IEEEtranN}
\bibliography{references}

\end{document}